\documentclass[conference]{IEEEtran}

\usepackage{cite}
\usepackage{amsmath,amssymb,amsfonts}
\usepackage{algorithmic}
\usepackage{graphicx}
\usepackage{xurl}
\usepackage{textcomp}
\usepackage{xcolor}
\def\BibTeX{{\rm B\kern-.05em{\sc i\kern-.025em b}\kern-.08em
    T\kern-.1667em\lower.7ex\hbox{E}\kern-.125emX}}
\begin{document}

\title{Acceptance of Autonomous Mobile and Humanoid Service Robots in  Application Contexts: The Role of Trust, Perceived Safety, and Intention to Use}

\author{
\IEEEauthorblockN{Michael Danner}
\IEEEauthorblockA{
\textit{Bochum University of Applied Sciences} \\
Bochum, Germany \\
ORCID: 0000-0002-8652-6905\\
}
\and
\IEEEauthorblockN{Jan Weber}
\IEEEauthorblockA{
\textit{Bochum University of Applied Sciences} \\
Bochum, Germany \\
ORCID: 0009-0003-4750-3369
}
\and
\IEEEauthorblockN{Bakir Hadžić}
\IEEEauthorblockA{
\textit{Reutlingen University of Applied Sciences} \\
Reutlingen, Germany \\
ORCID: 0009-0003-1197-7255 
}
\and
\IEEEauthorblockN{Wenjing Cao}
\IEEEauthorblockA{
\textit{Sophia University} \\
Tokyo, Japan \\
ORCID: 0000-0002-6546-8021
}
\and
\IEEEauthorblockN{Matthias R{\"a}tsch}
\IEEEauthorblockA{
\textit{Reutlingen University of Applied Sciences} \\
Reutlingen, Germany \\
ORCID: 0000-0002-8254-8293 
}
}

\maketitle

\begin{abstract}
Service robots are increasingly deployed in human-shared environments to provide orientation, information, and guidance. Their successful integration depends not only on technical performance, but also on human acceptance, particularly trust, perceived safety and security, and intention to use.

This paper examines students' acceptance of autonomous mobile and humanoid service robots using a scenario-based online survey. A $2 \times 3$ within-subject design combined two robot types with three application contexts: a university campus, a railway station, and a hospital. Across all scenarios, the robots performed comparable orientation and guidance tasks while navigating autonomously in shared environments. The analysis included 58 complete student responses.

Mobile service robots received significantly higher ratings than humanoid robots for trust and perceived safety and security. Application context also affected both constructs, with campus scenarios rated more positively than railway-station scenarios. No significant effects of robot type or context were found for intention to use. Trust showed the strongest positive association with intention to use, indicating that perceived reliability and predictability are central to students' willingness to interact with service robots.

The findings highlight the importance of robot embodiment, contextual appropriateness, and trust-oriented design for service robots in public and semi-public environments.
\end{abstract}


\section{Introduction}
\label{sec:introduction}

Service robots are increasingly moving beyond controlled industrial settings into environments shared with humans. In public and semi-public spaces, they may provide information, assist with orientation, or guide users to a destination. Such applications are relevant to university campuses, transport hubs, hospitals, and other everyday environments.

Their successful deployment depends not only on technical performance, but also on human acceptance. Even technically capable robots may be rejected if users perceive them as unreliable, unsafe, or inappropriate. Previous research has therefore identified trust, anxiety, perceived usefulness, social appropriateness, and intention to use as important dimensions of robot acceptance \cite{heerink2010almere,kraegeloh2019questionnaires}. Trust-related beliefs have also been shown to play a central role in shaping willingness to use service robots \cite{kraus2024beliefstrust}.

Acceptance is particularly important when robots operate autonomously in human-shared environments. In addition to deliberate interactions, public deployments create incidental encounters with passers-by, visitors, patients, and other bystanders \cite{pelikan2024publicstreets,hauser2024incidental}. Users must interpret robot behaviour, movement, and intent, even when they have not actively chosen to interact with the system. Perceived safety and security are therefore relevant alongside task utility. Movement speed, trajectory, predictability, and proximity can influence safety perception and trust during human--robot interaction \cite{haney2026safety}. Concerns may also extend beyond physical harm to data privacy and unauthorised manipulation.

Robot embodiment may further shape acceptance. Autonomous mobile service robots are usually designed around functional mobility and task efficiency, whereas humanoid robots may evoke stronger expectations regarding social presence and interaction quality. Anthropomorphic features can influence social perception, trust, willingness to engage, and readiness to follow robot recommendations \cite{stroessner2019socialperception,vanpinxteren2019trust,abdi2022anthropomorphism}. However, humanoid appearance does not necessarily lead to higher acceptance, as suitability may depend on the task and application context.

This study investigates students' acceptance of autonomous mobile and humanoid service robots using a scenario-based online survey. A $2 \times 3$ within-subject design combines two robot types with three contexts: a university campus, a railway station, and a hospital. Across all six scenarios, the robot performs a comparable service task by answering orientation-related questions and guiding users to a destination. The analysis includes 58 complete student responses.

The study examines how robot type and application context affect trust, perceived safety and security, and intention to use. It further investigates the relationships between these constructs. The paper contributes a controlled scenario-based comparison of mobile and humanoid service robots, identifies context-dependent acceptance patterns, and derives implications for human-centred deployment in public and semi-public environments.

The remainder of this paper is structured as follows. Section~\ref{sec:related_work} reviews relevant acceptance, trust, safety, and embodiment research. Section~\ref{sec:methodology} describes the study design and analysis. Section~\ref{sec:results} reports the findings. Section~\ref{sec:discussion_conclusion} discusses the results, limitations, and implications and concludes the paper.

\section{Related Work}
\label{sec:related_work}

\subsection{Acceptance Models for Service Robots}
\label{subsec:acceptance_models}

Technology acceptance research provides a foundation for analysing why users adopt new systems. The Technology Acceptance Model (TAM) identifies perceived usefulness and perceived ease of use as primary antecedents of behavioural intention \cite{davis1989tam}. The Unified Theory of Acceptance and Use of Technology (UTAUT) extends this perspective through performance expectancy, effort expectancy, social influence, and facilitating conditions \cite{venkatesh2003utaut}.

Service robots, however, differ from conventional information technologies because they are physically embodied, move autonomously, and may engage users socially. Their acceptance therefore involves not only instrumental utility, but also affective, social, and relational judgements. The Almere Model addresses these characteristics by adding constructs such as perceived sociability, enjoyment, trust, anxiety, and intention to use \cite{heerink2010almere}. Although developed for assistive social agents used by older adults, it has become an important reference for broader robot acceptance research. The review by Kr"ageloh et al. shows that the field now includes numerous questionnaires with partially overlapping constructs, highlighting the need for measures that are theoretically grounded but appropriate to the specific task and setting \cite{kraegeloh2019questionnaires}.

Trust is particularly important when a robot acts autonomously. Kraus et al. found that trustworthiness beliefs substantially explain intention to use and that trust in a specific robot can mediate the effects of broader acceptance beliefs \cite{kraus2024beliefstrust}. Robot acceptance should therefore be understood not only as an assessment of usefulness, but also as a judgement of an autonomous actor's reliability and behaviour.

Accordingly, the present study adopts a focused model comprising \emph{trust}, \emph{perceived safety and security}, and \emph{intention to use}. This compact set supports systematic comparison across robot embodiments and application contexts without introducing a large number of latent constructs.

\subsection{Trust and Perceived Safety and Security}
\label{subsec:trust_safety}

Trust allows users to form expectations about a robot's future behaviour and is therefore central to interactions with systems that navigate, respond to requests, and make autonomous decisions. Kraus et al. describe trust as a mechanism linking beliefs about service robots to behavioural intention and show that its antecedents may vary between public and private applications \cite{kraus2024beliefstrust}.

Perceived safety must be distinguished from technical safety. A robot may comply with safety requirements while still appearing unsafe to nearby users. Akalin et al. identify context, prior experience, familiarity, perceived control, transparency, and behavioural predictability as important determinants of perceived safety \cite{akalin2023taxonomy}. For mobile robots, users evaluate not only the task outcome, but also speed, trajectory, approach direction, proximity, and signalling. Haney and Liang's review indicates that these movement-related properties influence both perceived safety and trust, while predictable navigation and explicit signals can make robot behaviour easier to interpret \cite{haney2024safetyreview}.

In public and semi-public environments, safety concerns extend beyond physical collision risks. Users may also consider whether personal information is collected during interaction or whether the robot could be manipulated by unauthorised parties. The present study therefore uses the broader construct of perceived safety and security, covering physical safety, privacy, and unauthorised control, and examines its relationship with trust and intention to use.

\subsection{Humanoid and Non-Humanoid Robot Embodiment}
\label{subsec:robot_embodiment}

Robot embodiment influences whether a system is interpreted primarily as a functional machine, a social actor, or a combination of both. Mobile service robots commonly emphasise mobility and task efficiency through a wheeled platform, display, and speech interface. Humanoid robots provide stronger anthropomorphic cues and may evoke expectations concerning social presence, communication, and personality.

Stroessner and Benitez found that humanlike and gendered features affect robot evaluation and willingness for contact \cite{stroessner2019socialperception}. Van Pinxteren et al. similarly discuss anthropomorphic design as a potential antecedent of trust in humanoid service robots, while stressing that its effect depends on social functioning and user expectations \cite{vanpinxteren2019trust}. Abdi et al. showed that higher anthropomorphism can increase willingness to follow service-robot recommendations \cite{abdi2022anthropomorphism}. These findings do not establish a universal preference for humanoid robots; rather, they indicate that embodiment must fit the task and interaction setting.

Beyond appearance, socially meaningful embodiment may also depend on consistent behavioural characteristics. Yorita et al., including Hadžić, discuss whether AI robots require a personality and a qualitative identity to support enduring relationships and coexistence with humans \cite{yorita2024necessary}. This perspective is relevant to acceptance because humanoid form may create expectations not only of humanlike appearance, but also of coherent and recognisable behaviour over time. A mismatch between embodiment and behavioural capability could therefore reduce predictability or trust.

The present study compares functional mobile and humanoid robots while holding the service task constant. This design makes it possible to examine whether acceptance differences are associated with robot type rather than with different capabilities or task descriptions.

\subsection{Context-Dependent Acceptance in Human-Shared Environments}
\label{subsec:context_acceptance}

Acceptance is also shaped by the environment in which a robot is encountered. Service settings differ in familiarity, social norms, time pressure, vulnerability, and perceived risk. Li et al. found that acceptance factors vary between experience-oriented and credence-oriented services, demonstrating that context is not merely a neutral backdrop \cite{li2023servicecontexts}.

Public deployments also involve people who did not actively choose to interact with the robot. Pelikan et al. show that encounters with autonomous robots in public streets include noticing, ignoring, observing, and adapting one's walking path, in addition to deliberate use \cite{pelikan2024publicstreets}. Such incidental interactions require bystanders to interpret a robot's movement and intentions with limited information. Kraus et al. likewise found that social influence contributes differently to trust formation across public and private service contexts \cite{kraus2024beliefstrust}.

Campuses, railway stations, and hospitals offer a useful comparison because the orientation task can remain similar while situational conditions differ. A campus is generally familiar and structured for students; a railway station may involve crowds and time pressure; and a hospital may combine organisational complexity with user vulnerability. These differences may influence trust and perceived safety even when the robot provides the same service.

Existing research has examined acceptance models, robot trust, anthropomorphism, and public deployment, but these strands are rarely combined in a design that systematically crosses robot embodiment and context. The present study addresses this gap through a $2 \times 3$ within-subject comparison of autonomous mobile and humanoid service robots across campus, railway-station, and hospital scenarios. It thereby examines the main and combined effects of robot type and context, as well as the relationships between trust, perceived safety and security, and intention to use.

\subsection{Research Questions}
\label{subsec:research_questions}

Based on the outlined research gap, this study addresses the following research questions:

\begin{itemize}
    \item \textbf{RQ1:} How do autonomous mobile and humanoid service robots differ with regard to students' perceived trust, perceived safety, and intention to use?
    
    \item \textbf{RQ2:} How does the application context influence students' perceived trust, perceived safety, and intention to use service robots?
    
    \item \textbf{RQ3:} Is there an interaction between robot type and application context in shaping trust, perceived safety, and intention to use?
    
    \item \textbf{RQ4:} How are perceived safety, trust, and intention to use related in the evaluation of service robots?
\end{itemize}

\subsection{Hypotheses}
\label{subsec:hypotheses}

Based on previous research on service robot acceptance, trust, and perceived safety, the following hypotheses are proposed:

\begin{itemize}
    \item \textbf{H1:} Higher perceived safety is associated with higher trust in service robots.
    
    \item \textbf{H2:} Higher perceived safety is associated with a higher intention to use service robots.
    
    \item \textbf{H3:} Higher trust in service robots is associated with a higher intention to use them.
\end{itemize}

\begin{itemize}
    \setcounter{enumi}{3}
    \item \textbf{H4:} Students' evaluations of trust, perceived safety, and intention to use differ between autonomous mobile and humanoid service robots.
    
    \item \textbf{H5:} Students' evaluations of trust, perceived safety, and intention to use differ across the three application contexts: university campus, railway station, and hospital.
    
    \item \textbf{H6:} The effect of robot type on trust, perceived safety, and intention to use depends on the application context.
\end{itemize}

\section{Methodology}
\label{sec:methodology}

\subsection{Study Design}
\label{subsec:study_design}

The study was designed as a scenario-based online survey investigating students' acceptance of service robots in everyday application contexts. A $2 \times 3$ within-subject design was used. The first factor was \emph{robot type}, with two levels: an autonomous mobile service robot and a humanoid service robot. The second factor was \emph{application context}, with three levels: a university campus, a railway station, and a hospital. Each participant evaluated all six combinations of robot type and application context.

The within-subject design enabled direct comparisons of robot types and contexts within the same participants, thereby reducing variability caused by individual differences. It also allowed the examination of the main effects of robot type and context and their interaction. The six scenarios were presented in randomised order to reduce potential sequence and carry-over effects.

\subsection{Scenarios and Measures}
\label{subsec:scenarios}

The scenarios described service robots performing comparable orientation, information, and guidance tasks in three environments. Across all conditions, the robot could answer simple questions, provide orientation-related information, and guide the user to a requested destination. The service function was deliberately held constant across robot types and contexts to support a controlled comparison of embodiment and application context.

The campus scenario described a student looking for a seminar room in a partially unfamiliar university building. The railway-station scenario described a traveller looking for a platform, exit, ticket machine, or service point in a large and moderately crowded station. The hospital scenario described a visitor looking for a ward, outpatient clinic, registration desk, or waiting area in an unfamiliar hospital. Other people were described as being present in all scenarios, and participants were informed that parts of the interaction could potentially be overheard.

For each context, two robot versions were presented. The autonomous mobile service robot was depicted as a wheeled system equipped with a display and speech interface. The humanoid service robot had a human-like body shape and a speech interface. Both robot types were described as navigating autonomously, recognising people and obstacles, and adapting their movements to the surrounding environment. Each scenario was accompanied by a visual stimulus representing the respective robot and context.

After each scenario, participants rated nine statements on a seven-point Likert scale ranging from 1 (\emph{strongly disagree}) to 7 (\emph{strongly agree}). We used for each item of the constructs \emph{trust}, \emph{perceived safety and security}, and \emph{intention to use}.

The trust items assessed whether participants considered the robot reliable, whether its behaviour and movement appeared understandable and predictable, and whether they would trust its information or directions. Perceived safety and security covered three aspects: physical safety in relation to malfunctions or unexpected movements, privacy in relation to the collection or disclosure of personal information, and security against manipulation or unauthorised control by third parties.

Intention to use was measured through participants' willingness to approach the robot when requiring orientation assistance, accept a route suggested by the robot or follow its guidance, and use a comparable robot again for orientation and information tasks. 

\subsection{Questionnaire Structure}
\label{subsec:questionnaire_structure}

Participants subsequently evaluated the six randomly ordered scenarios. Each scenario page contained a description of the situation, a visual representation of the robot in the respective environment, a task reminder, and the nine acceptance items. At the end of the questionnaire, participants could optionally provide open-text comments about perceived opportunities and concerns associated with service robots.

The questionnaire was implemented using SoSci Survey and was available in German, English, and Japanese.

\subsection{Participants and Data Collection}
\label{subsec:participants_data_collection}

The current data collection was primarily conducted through Bochum University of Applied Sciences. A total of 95 survey sessions were recorded. Five participants did not provide consent, and 32 interviews were incomplete. The analysis therefore included 58 complete interviews with valid consent. No responses were missing for the 54 scenario-specific acceptance items in these cases.

The participants had a mean age of 25.43 years ($SD=7.34$, range 19--59) and were, on average, in their 5.67th semester ($SD=3.46$). Fifty participants identified as male, six as female, one as diverse, and one did not specify a gender. Most participants were enrolled in technical programmes: 32 reported electrical engineering or computer science as their field, and 22 reported mechatronics or mechanical engineering. The remaining four participants represented other fields or did not specify a field.

Of the complete responses, 47 used the German questionnaire, seven used the English version, and four used the Japanese version. All were treated as valid responses. The median completion time was approximately 9.1 minutes.

\subsection{Data Analysis}
\label{subsec:data_analysis}

For each completed interview, mean scores for trust, perceived safety and security, and intention to use were calculated separately for each of the six experimental conditions.
Internal consistency was assessed using Cronbach's alpha for each three-item construct and condition.
Descriptive statistics were calculated for every combination of robot type and context. Separate $2 \times 3$ repeated-measures analyses of variance were conducted for trust, perceived safety and security, and intention to use. 
Robot type and application context were treated as within-subject factors, and partial eta squared ($\eta_p^2$) was reported as the effect-size measure.

Greenhouse--Geisser-corrected degrees of freedom and $p$-values were reported for effects involving the three-level context factor. Where an omnibus context effect was significant, paired comparisons were conducted on scores averaged across robot types, with Holm correction applied to account for multiple comparisons.

Finally, participant-level mean scores were calculated by averaging each construct across all six scenarios. Pearson correlations were then used to examine the relationships between perceived safety and security, trust, and intention to use.

\subsection{Ethical Considerations}
\label{subsec:ethical_considerations}

Participation was voluntary and anonymous. Participants were informed about the purpose and estimated duration of the study, the anonymous processing of their responses, and their right to discontinue participation without providing a reason. No names, student identification numbers, email addresses, or other directly identifying information were collected. Results were analysed and reported only in aggregated form.

\section{Results}
\label{sec:results}

\subsection{Descriptive Results and Reliability}
\label{subsec:descriptive_results}

The analysis included 58 complete and valid responses. All scales ranged from 1 to 7, with higher values indicating greater trust, perceived safety and security, or intention to use. Table~\ref{tab:descriptives_condition} presents the condition means and standard deviations.

\begin{table}[t]
\centering
\caption{Ratings by context and robot type, reported as $M$ ($SD$).}
\label{tab:descriptives_condition}
\begin{tabular}{llccc}
\hline
Context & Robot & Trust & Safety/Sec. & Intention \\
\hline
Campus
& Mobile
& 5.65 (1.05)
& 4.89 (1.25)
& 5.44 (1.07) \\
Campus
& Humanoid
& 5.31 (1.03)
& 4.64 (1.30)
& 5.28 (1.01) \\
Railway
& Mobile
& 5.36 (1.07)
& 4.56 (1.20)
& 5.11 (1.29) \\
Railway
& Humanoid
& 5.21 (0.94)
& 4.45 (1.16)
& 5.15 (0.98) \\
Hospital
& Mobile
& 5.36 (1.07)
& 4.70 (1.35)
& 5.29 (1.10) \\
Hospital
& Humanoid
& 5.25 (0.98)
& 4.44 (1.22)
& 5.19 (1.06) \\
\hline
\end{tabular}
\end{table}

Ratings were moderately positive across all conditions. Trust and intention to use were consistently above the scale midpoint, while perceived safety and security received somewhat lower ratings. Averaged across contexts, mobile robots received higher scores than humanoid robots for trust ($M=5.46$ versus $M=5.26$) and perceived safety and security ($M=4.72$ versus $M=4.51$). Intention to use was similar for mobile ($M=5.28$) and humanoid robots ($M=5.20$).

\begin{figure}[t]
\centering
\includegraphics[width=0.8\linewidth]{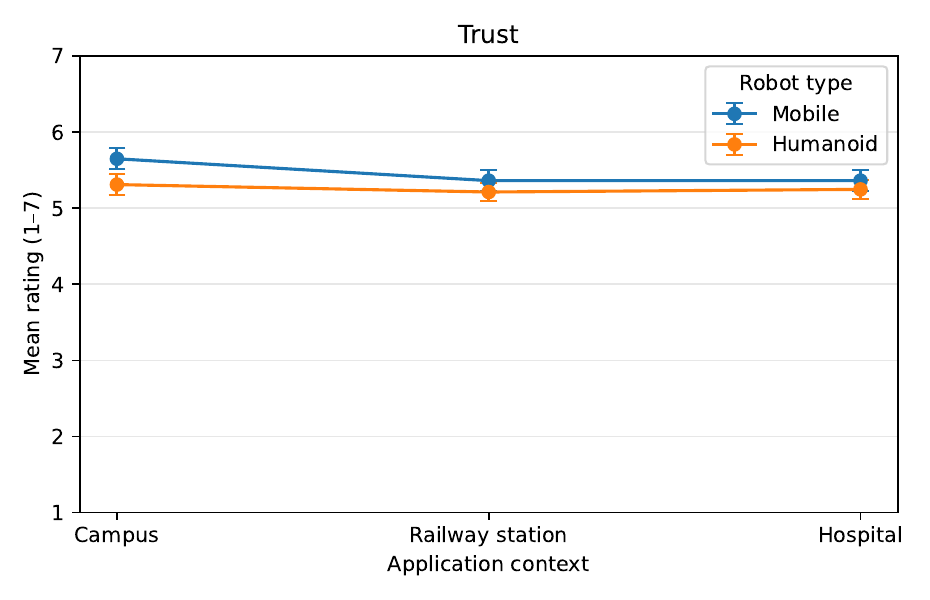}
\caption{Mean trust ratings by context and robot type. Error bars indicate standard errors.}
\label{fig:trust_context_robot}
\end{figure}

\begin{figure}[t]
\centering
\includegraphics[width=0.8\linewidth]{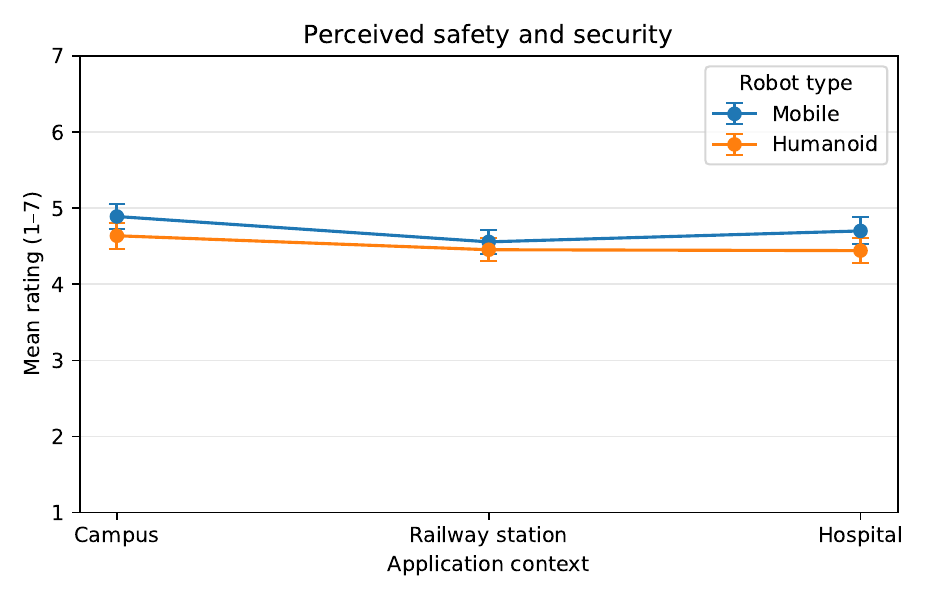}
\caption{Mean perceived safety and security ratings by context and robot type. Error bars indicate standard errors.}
\label{fig:safety_context_robot}
\end{figure}

The trust scale showed acceptable to excellent internal consistency across the six conditions, with Cronbach's alpha ranging from .74 to .92. Intention to use also showed consistently good reliability, with alpha values between .82 and .88.

For perceived safety and security, alpha values ranged from .68 to .81. Reliability was therefore acceptable in most conditions, although it fell slightly below .70 in the humanoid railway-station condition. This comparatively lower consistency may reflect the deliberately broad operationalisation of the construct, which combined physical safety, privacy, and protection against unauthorised manipulation.

\subsection{Effects of Robot Type and Context}
\label{subsec:anova_results}

Separate $2 \times 3$ repeated-measures ANOVAs were conducted for the three dependent variables. Table~\ref{tab:anova_results} summarises the results.

\begin{table}[t]
\centering
\caption{Repeated-measures ANOVA results.}
\label{tab:anova_results}
\begin{tabular}{llccc}
\hline
DV & Effect & $F$ & $p$ & $\eta_p^2$ \\
\hline
Trust
& Robot type
& 6.38
& .014
& .101 \\
Trust
& Context
& 3.83
& .026
& .063 \\
Trust
& Robot $\times$ context
& 1.81
& .172
& .031 \\
Safety/Sec.
& Robot type
& 8.30
& .006
& .127 \\
Safety/Sec.
& Context
& 3.98
& .023
& .065 \\
Safety/Sec.
& Robot $\times$ context
& 1.26
& .287
& .022 \\
Intention
& Robot type
& 1.12
& .294
& .019 \\
Intention
& Context
& 2.93
& .060
& .049 \\
Intention
& Robot $\times$ context
& 1.05
& .347
& .018 \\
\hline
\end{tabular}
\end{table}

For trust, there was a significant main effect of robot type, $F(1,57)=6.38$, $p=.014$, $\eta_p^2=.101$. Participants reported higher trust in mobile service robots than in humanoid service robots. The context effect was also significant, $F(1.93,109.80)=3.83$, $p=.026$, $\eta_p^2=.063$. Holm-corrected comparisons showed that trust was higher in the campus context than in the railway-station context, $p_{\mathrm{Holm}}=.040$. The difference between campus and hospital was not significant after correction. The robot-type-by-context interaction was not significant.

For perceived safety and security, there was a significant main effect of robot type, $F(1,57)=8.30$, $p=.006$, $\eta_p^2=.127$. Mobile robots were perceived as safer and more secure than humanoid robots. The context effect was also significant, $F(1.93,110.25)=3.98$, $p=.023$, $\eta_p^2=.065$. Perceived safety and security was significantly higher on campus than at the railway station, $p_{\mathrm{Holm}}=.043$. No significant interaction between robot type and context was found.

For intention to use, neither robot type, $F(1,57)=1.12$, $p=.294$, $\eta_p^2=.019$, nor context, $F(1.93,110.04)=2.93$, $p=.060$, $\eta_p^2=.049$, reached statistical significance. The interaction effect was also not significant. Thus, willingness to use the robots remained comparatively stable across the six conditions.

\subsection{Relationships Between Constructs}
\label{subsec:correlations}

Pearson correlations were calculated using participant-level scores averaged across all six conditions. Table~\ref{tab:correlations} presents the results.

\begin{table}[t]
\centering
\caption{Pearson correlations between participant-level construct means.}
\label{tab:correlations}
\begin{tabular}{lcc}
\hline
Relationship & $r$ & $p$ \\
\hline
Safety/Sec. -- Trust & .65 & $<.001$ \\
Safety/Sec. -- Intention & .42 & .001 \\
Trust -- Intention & .75 & $<.001$ \\
\hline
\end{tabular}
\end{table}

Perceived safety and security was strongly and positively associated with trust, $r=.65$, $p<.001$. It was also moderately associated with intention to use, $r=.42$, $p=.001$. The strongest relationship was observed between trust and intention to use, $r=.75$, $p<.001$. Participants who evaluated the robots as more trustworthy were therefore substantially more willing to use them. These correlations indicate associations between the constructs but do not establish causal relationships.
\section{Discussion and Conclusion}
\label{sec:discussion_conclusion}

This study examined students' acceptance of autonomous mobile and humanoid service robots across campus, railway-station, and hospital scenarios. The findings show that both robot embodiment and application context influenced trust and perceived safety and security, whereas intention to use remained comparatively stable.

Mobile service robots received significantly higher trust and safety/security ratings than humanoid robots. This suggests that a functional wheeled design may communicate a clearer relationship between form and purpose for orientation and guidance tasks. Humanoid embodiment, by contrast, may evoke stronger expectations concerning social intelligence, communication, and behavioural competence. When these expectations are not explicitly fulfilled, human-like appearance may provide no acceptance advantage.

Despite these differences, intention to use did not vary significantly between robot types. Participants were generally willing to use both robots, indicating that the practical benefit of receiving directions or guidance may be sufficient to support use even when trust and safety perceptions differ. Trust and perceived safety may therefore be more sensitive to embodiment than behavioural intention in simple, low-commitment service tasks.

Application context also affected evaluations. The campus setting received significantly higher trust and safety/security ratings than the railway-station setting. Familiarity is a plausible explanation, as the participants were students and could easily imagine the campus scenario. Railway stations are typically less predictable and involve crowds, luggage, time pressure, and unfamiliar people, which may increase concerns about robot movement, privacy, or unauthorised interference. The hospital context did not differ significantly after correction for multiple comparisons, possibly because it combines structured service processes with sensitive information and vulnerable users.

No significant robot-type-by-context interactions were found. The relative advantage of mobile robots therefore appeared consistent across the three environments rather than being limited to one specific context.

Trust showed the strongest association with intention to use. Perceived safety and security was strongly related to trust and moderately related to intention. This pattern is consistent with the assumption that safety-related perceptions contribute to trust, which in turn is closely associated with willingness to use. However, the correlational design does not permit causal conclusions.

The study has several limitations. The sample of 58 participants was predominantly male, technically oriented, and recruited mainly from one university. The scenario-based design also could not reproduce real movement, proximity, sound, or navigation errors. In addition, the safety/security measure combined physical safety, privacy, and unauthorised control, which should be examined separately in future work.

Further data collection at Reutlingen University and Sophia University Tokyo will enable broader demographic and cultural comparisons. Future studies should also include video-based or real-world interactions and investigate trust as a possible mediator using multilevel methods.

In conclusion, students were generally willing to use service robots for orientation and guidance. Acceptance was nevertheless shaped by embodiment, context, trust, and perceived safety and security. Service-robot design should therefore prioritise predictable behaviour, transparent interaction, and a form that matches the intended task and environment.

\bibliographystyle{IEEEtran}
\bibliography{IEEEabrv,SCISbibtex}

\end{document}